\documentclass{article}
\usepackage[final]{neurips_2026}
\makeatletter
\renewcommand{\@noticestring}{RoboSynChallenge 2026}
\makeatother
\usepackage[T1]{fontenc}
\usepackage{booktabs,graphicx,tabularx,array,needspace,amsmath,amssymb}
\usepackage[hidelinks]{hyperref}
\usepackage{natbib}
\newcolumntype{L}[1]{>{\raggedright\arraybackslash}p{#1}}
\newcolumntype{Y}{>{\raggedright\arraybackslash}X}

\title{HiPA: History-Aware Policy Adaptation\\for the NeurIPS 2026 RoboSynChallenge}
\author{Yucheng Zhou, Wenbo Wang \\ Robo team \\ \texttt{wwenbo021@gmail.com}}
\begin{document}
\maketitle
\begin{abstract}
We describe a task-specific policy suite for the ten manipulation tasks of
RoboSynChallenge. The suite combines a common data preparation and evaluation
workflow with six ACT policies, three LiLa-WAM policies, and one SmolVLA
policy. Our adaptations include regenerated demonstrations with wider
randomization, task-specific trajectory processing, and history-frame
feature gating for item assembly. Local simulation evaluations report
98\% success for a mixer policy trained from scratch on an expanded
synthetic corpus, 98\% for a table-rearrangement policy obtained by staged
finetuning, and 87\% for the history-gated assembly policy, each over 100
episodes. Exploratory experiments show that the effects of additional data
and finetuning depend on the task and implementation. Real-data mixing
experiments include normalization and representation issues and do not
isolate the intrinsic value of real demonstrations. We report simulation
results only and distinguish local measurements from the available official
preliminary score.
\end{abstract}

\section{Introduction}
Learning manipulation policies from demonstrations requires both sufficient
coverage of task conditions and a training procedure that can use that
coverage effectively. RoboSynChallenge studies synthesized manipulation
experience as a route to skill generalization \citep{robosynchallenge}.
Its simulation environment allows additional expert trajectories to be
collected under controlled variations, making data generation and policy
adaptation central parts of a competition entry.

Our entry covers ten tasks, including assembly, rearrangement, pouring,
and object hand-over. These tasks differ in their action interfaces,
temporal dependencies, and available baseline policies. Consequently,
expanding a demonstration set does not by itself determine how a policy
should be updated. A complete solution must specify which trajectories
are retained, whether a model is retrained or finetuned, and how its
checkpoint is evaluated. The report addresses these decisions jointly,
while retaining a separate policy for each task.

We organize the system around a common preparation and evaluation workflow
with three policy families: ACT \citep{zhao2023act}, LiLa-WAM, and SmolVLA
\citep{shukor2025smolvla}. Within the ACT branch, we investigate regenerated
simulation data, removal of irrelevant post-success motion, and a
history-frame feature gate for assembly. The other branches retain their
own task interfaces and baseline architectures. This organization enables
task-specific adaptations without assuming shared weights or a single
architecture across all ten tasks.

We document the resulting policy suite and the evidence behind its design.
The recorded gains arise from synthetic-data retraining for mixer, staged
finetuning for table rearrangement, and history features for assembly.
Unsuccessful adaptation runs provide complementary evidence, with
normalization failures limiting their interpretation. We distinguish local
simulation measurements from official scores.

\section{Approach}
\subsection{System overview}
\begin{figure}[!htbp]
\centering
\includegraphics[width=\linewidth]{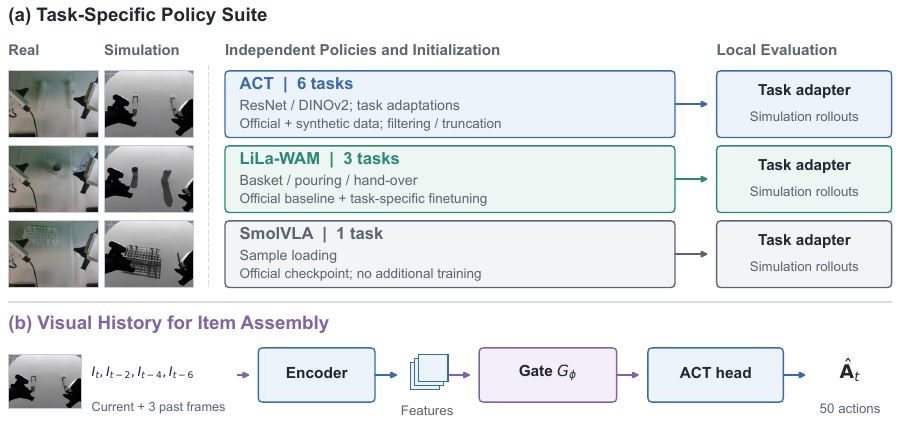}
\caption{\textbf{Policy suite and assembly adaptation.} (a) Independent task
policies follow a common evaluation workflow; they do not share weights or
combine outputs. Selected synthetic data are used where applicable. (b) The visual-history path in the
assembly ACT policy; $G_\phi$ denotes the recorded feature-fusion module.
Nonvisual conditioning and the training-only CVAE encoder are omitted.
Scene thumbnails are illustrative examples from the
\href{https://github.com/EDEM-AI/RoboSynChallenge}{official benchmark repository},
not outputs of our policies.}
\label{fig:overview}
\end{figure}

Figure~\ref{fig:overview} separates the common workflow from the three policy
families. Table~\ref{tab:policies} gives the task mapping. Each task uses its
own data, checkpoint, normalization statistics, and deployment adapter.

\begin{table}[!htbp]
\caption{Task-to-policy mapping in the existing submission record.}
\label{tab:policies}\centering\small
\setlength{\tabcolsep}{4pt}
\begin{tabularx}{\linewidth}{@{}L{3.5cm}L{2.2cm}Y@{}}
\toprule Task(s) & Policy family & Main configuration or adaptation \\\midrule
Item assembly & ACT & ResNet18; history-frame feature gate \\
Table rearrangement; mixer operating & ACT & ResNet18; staged finetuning for table, synthetic-data retraining for mixer \\
Drawer open-and-place; manipulate pipette & ACT & DINOv2 with the last four blocks unfrozen; raised tail learning rate for pipette \\
Click-bell & ACT & Bellstop trajectory truncation; 600 simulated demonstrations \\
Handle basket; water pouring; items hand-over & LiLa-WAM & Official baseline stack; task-specific action spaces \\
Sample loading & SmolVLA & 1000 simulation demonstrations \\\bottomrule
\end{tabularx}
\end{table}

\subsection{Data preparation and augmentation}
For task $j$, let $\mathcal{D}^{\rm off}_j$ denote official demonstrations
and $\mathcal{D}^{\rm syn}_j$ additional generated demonstrations. At stage
$r$, the simulation training corpus is represented as
\begin{equation}
\mathcal{D}^{(r)}_j=
\mathcal{S}^{(r)}_j(\mathcal{D}^{\rm off}_j)
\cup\mathcal{F}^{(r)}_j(\mathcal{D}^{\rm syn}_j),
\label{eq:data}
\end{equation}
where $\mathcal{S}$ selects the official subset and $\mathcal{F}$ selects
and filters additions; either can be empty. This notation distinguishes a
stage's training set from the cumulative inventory and does not prescribe
sampling weights. Real-data mixtures are discussed separately in Section~3.3.

The simulation corpus is generated using official scripted experts in the
DexSim/EmbodiChain stack and converted to LeRobot v2.1 format, including
forward-kinematics (FK) end-effector channels. Additional expert-successful
episodes are collected under modified configurations with automatic retry.
Recorded variations include a twofold symmetric position-range expansion
for mixer, basket pitch up to $\pm30^\circ$, and bell scales
$\{1.00,1.41,2.00\}$. The original record also names friction, rotation, and
spawn randomization; their complete per-task ranges require configuration
verification.

For click-bell, the \textbf{bellstop} preprocessing truncates each trajectory
when the bell is struck, removing the subsequent raise-arm motion. The
submitted run uses 600 simulated episodes (200 at each of three scales),
with unchanged architecture and training hyperparameters. Table
rearrangement uses 1,000 official episodes plus 560 regenerated and 1,800
variant episodes across stages; the 3,360 available episodes should not be
interpreted as a single pooled training set. The assembly inventory lists
2,500 official episodes and approximately 1,100 additions (200 regenerated
and approximately 900 strict-filtered), with an exact recorded total of
3,596 episodes / 1.14M frames. The result table uses approximately 3,600;
whether both counts refer to the same dataset snapshot requires verification.

\paragraph{Data-accounting exceptions.}
The mixer result row describes a 1,500-episode training set, while another
passage identifies a 1,760-episode final corpus containing 60 real episodes;
a third calls the submitted policy simulation-only. These descriptions must
be reconciled against the checkpoint configuration. Pipette lists
2,000--3,053 official episodes and a total of 3,053; drawer lists 2,000;
hand-over lists 2,000 (v2/v3). Basket and pouring inventories combine
exploratory subsets and do not yet identify one final training corpus.
The complete original inventory is retained in the revision notes.

\subsection{Policy architecture and adaptations}
\paragraph{ACT policies.}
Six tasks use ACT \citep{zhao2023act}. For observation $o_t$, proprioceptive
state $s_t$, and latent variable $z$, the policy predicts a length-$H$ action
chunk rather than a single action:
\begin{equation}
\widehat{\mathbf A}_t=\pi_\theta(o_t,z),\qquad
\mathbf A_t=(a_t,\ldots,a_{t+H-1}),\qquad H=50.
\label{eq:chunk}
\end{equation}
The recorded training objective combines action reconstruction and the
standard ACT prior regularizer:
\begin{equation}
\begin{aligned}
\mathcal L_{\rm ACT}={}&
\mathbb E_{(o_t,\mathbf A_t),\,z\sim q_\psi}
\!\left[\ell_1(\widehat{\mathbf A}_t,\mathbf A_t)\right] \\
&+\beta\,\mathbb E_{(s_t,\mathbf A_t)}
D_{\rm KL}\!\left(q_\psi(z\mid\mathbf A_t,s_t)\,\|\,\mathcal N(0,I)\right).
\end{aligned}
\label{eq:act}
\end{equation}
where data tuples are sampled from the current training stage,
$q_\psi$ is the training-time CVAE encoder, $\ell_1$ is the action
reconstruction loss, $\beta=10$, and the latent dimension is 32.
Mixer, table, and assembly use ResNet18. Drawer and pipette use DINOv2
ViT-S/14 \citep{oquab2023dinov2} with the last four blocks unfrozen;
pipette uses a backbone-tail learning rate of $10^{-5}$.
Click-bell's encoder configuration still requires run-config verification.

\paragraph{History-frame gating for assembly.}
The previous three frames, sampled with stride two, are encoded separately
and combined with the current feature map using a learned per-element
gating module. We denote this recorded operation at the module level by
\begin{equation}
\widetilde f_t=G_\phi(f_t,f_{t-2},f_{t-4},f_{t-6}),\qquad
\mathcal L_{\rm assembly}=\mathcal L_{\rm ACT}+0.1\,\mathcal L_{\rm rec},
\label{eq:history}
\end{equation}
where $f$ denotes visual features and $\mathcal L_{\rm rec}$ is the reported
auxiliary reconstruction loss. Fusion is in feature space, not pixel space.
Equation~\eqref{eq:history} expresses the available module-level description;
it does not assume a specific gate nonlinearity or encoder weight sharing.
The exact gate parameterization, reconstruction target, and history-buffer
initialization must be verified against the implementation.

\paragraph{Other policy families.}
Basket, pouring, and hand-over use the official LiLa-WAM stack with the
recorded task-specific action spaces: joint-space actions for basket and
pouring, and end-effector poses for hand-over. Sample loading uses the
official SmolVLA checkpoint \citep{shukor2025smolvla} with finetuning. These branches do not
inherit the ACT history module or ACT training objective.

\subsection{Deployment}
Each task uses the official adapter in \texttt{policy/<task>/eval.sh}.
ACT deployment is described as 25\,Hz control with 50-step chunks executed
open-loop; click-bell also has experiments with other execution settings.
LiLa-WAM retains its task adapter; its low-level control configuration needs
to be reconciled with the original generic EE-pose-controller description.
Normalization statistics are pinned to those used by each checkpoint.
The source identifies the private, organizer-authorized repository
\texttt{learn-more-1/robosyn-submission}, per-task HuggingFace checkpoints,
and a README hash mapping. Reproduction uses
\texttt{bash policy/<task>/eval.sh <task> <setting> <ckpt> <gpu>}; exact
commands and metrics JSONs are recorded under \texttt{docs/<task>/}.
These external artifacts have not been independently checked in this revision.

\section{Experimental Setup and Results}
\subsection{Training and evaluation setup}
The nominal ACT training budget is 100K steps, with checkpoints every
5--10K; the recorded runs also include longer training (pipette at 185K)
and earlier selected checkpoints (assembly at 5K). Finetuning initializes
from a chosen checkpoint with a fresh optimizer and schedule. Recorded
learning rates are $10^{-6}$--$2\times10^{-6}$ for LiLa-WAM and $10^{-5}$
for ACT. Compute is reported as four RTX 4090 GPUs (24\,GB) with torchrun
DDP: 8--18 hours for a 100K-step ACT run and 20--38 hours for 15--20
LiLa-WAM epochs. 

Local evaluation uses the challenge simulation stack at revision
\texttt{8818c82}, EmbodiChain v0.2.4.post1, random settings, headless
rendering, the environment success criteria, timeout 500, a fixed high
camera, and expert-feasibility seed filtering. The recorded selection
procedure screens checkpoints over 20 episodes and confirms candidates over
100; drawer is an explicit exception with only 20 episodes reported.
The independence of selection and final evaluation episodes is not documented,
so these local results are not presented as independently held-out estimates.
Seed zero is used where supported, with other seeds noted explicitly.
For $N$ evaluation episodes, the reported success percentage is
\begin{equation}
\widehat{\mathrm{SR}}=\frac{100}{N}\sum_{i=1}^{N}
\mathbf{1}\{\text{episode }i\text{ satisfies the environment success criterion}\}.
\label{eq:success}
\end{equation}
We retain each result's $N$ and evaluation setting; a 20-episode screening
score is not pooled with a 100-episode confirmation score.

\subsection{Recorded submission results}
Table~\ref{tab:results} preserves the main recorded results while separating
local and official measurements. The exact mixer submission identity remains
unresolved. The only official preliminary score in the available record is
4\% for sample loading, compared with 12\% locally. The cause of this gap
has not been established. An end-to-end smoke check (three episodes per
task, fresh clone and anonymous checkpoint download) is recorded as passing
for all ten task integrations; this is a packaging check, not a success-rate
estimate.

\begin{table}[!htbp]
\caption{Local simulation results. K: training steps; checkpoint ep.: training epochs;
evaluation ep.: episodes. Official scores: sample loading 4\%; others pending.}
\label{tab:results}\centering\small
\setlength{\tabcolsep}{3pt}
\begin{tabular*}{\linewidth}{@{}l@{\extracolsep{\fill}}ll l@{}}
\toprule Task & Checkpoint & Success & Evaluation \\\midrule
Table rearrangement & ACT ft1800 / 100K & 98\% & 100 ep., seed 0 \\
Mixer operating$^*$ & ACT / 80K & 98\% & 100 ep., seeds 0/1 \\
Item assembly & ACT history / 5K & 87\% & 100 ep., seed 0 \\
Drawer open-and-place & ACT DINOv2 / 100K & 100\% & 20 ep. (20/20) \\
Click-bell & ACT bellstop / 80K & 91\%; 96\% & 100/seed, seeds 0/1 \\
Handle basket & LiLa-WAM e34 / ep.\ 1 & 84\% & 100 ep., seed 0 \\
Water pouring & LiLa-WAM ft2 / ep.\ 6 & 93\% & 100 ep., seed 0 \\
Items hand-over & LiLa-WAM / ep.\ 20 & 66\% & 100 ep. \\
Manipulate pipette & ACT DINOv2 / 185K & 72\% & 100 ep., seed 0 \\
Sample loading & SmolVLA ft1000 / 30k & 12\% & 100ep., seed 0 \\\bottomrule
\end{tabular*}
\par\smallskip\raggedright\footnotesize
$^*$Mixer: 1,500 training episodes; final submission identity unresolved.
Table uses \texttt{act\_step}=50. Click-bell's 89--94\% under other execution
settings is excluded from the listed seed results.
\end{table}

\subsection{Key comparisons}
Table~\ref{tab:comparisons} organizes the main comparisons without assuming
that their controls or sample sizes are interchangeable.
\begin{table}[!htbp]
\centering\small\setlength{\tabcolsep}{4pt}
\caption{Selected comparisons from the existing record. Baseline protocols and
matched settings require verification where not specified.}
\label{tab:comparisons}
\begin{tabular*}{\linewidth}{@{}l@{\extracolsep{\fill}}ll@{}}
\toprule Task & Intervention & Recorded success \\\midrule
Mixer & 1,000 $\to$ 1,500 episodes; scratch & 74\% $\to$ 98\% \\
Table rearrangement & Regeneration + staged finetuning & 85--90\% $\to$ 90\% $\to$ 98\% \\
Assembly & History gate; scratch / finetuning & 76\% $\to$ 87\% / 69\% \\
Assembly & Strict filtering; finetuning & 83\% $\to$ 63\% \\
Basket & Wide synthetic-variant finetuning & 84\% $\to$ 43\% \\
Drawer & Real + variant data; finetuning & 100\% $\to$ 5\% \\\bottomrule
\end{tabular*}
\end{table}
\paragraph{Synthetic data and training strategy.}
Mixer's recorded 1,000-episode baseline achieves 74\%; training from scratch
with 500 regenerated episodes gives 98\% over 100 episodes. Separate
20-episode screenings reach 100\% across checkpoints from 60K to 150K;
these should not be combined with the 100-episode measurement as a score
range. Table rearrangement improves from a recorded 85--90\% baseline to
90\% after the 560-episode regeneration stage and 98\% after the
1,800-variant finetuning stage. This is positive evidence for staged
finetuning on this task, not for universal superiority of scratch training.

\Needspace{4\baselineskip}
\paragraph{History and filtering.}
Assembly's reported comparison is 76\% without the history module versus
87\% with it when trained from scratch; adding it by finetuning gives 69\%.
The corresponding data, budgets, seeds, and selection protocol need to be
matched before attributing the entire difference to architecture. Separate
corpus-scaling experiments (2,500 to approximately 3,600 episodes) plateau
at 73--76\%. Strict success filtering tightens assembly tolerances from
$15^\circ$/2\,cm/3\,mm to $5^\circ$/1\,cm/3\,mm through environment-variable
gating; its finetuning comparison is 63\% versus an 83\% control. This is
a different baseline and must not be merged with the 76\% gate comparison.

\paragraph{Real-data mixing.}
Exploratory runs project approximately 60 real episodes per task into a
14-dimensional simulation observation schema through joint subsampling,
10-to-25\,Hz timestamp conversion, FK poses, zero-padded velocity/contact
channels, and video re-encoding. The exact temporal interpolation and action
alignment need verification. The source claims over 90\% synthetic gradient
contribution, but no measurement or sampling configuration is supplied;
we do not treat it as a verified mixing ratio. No real-only model is reported.

Basket's 90-sim/60-real run decreases through 75, 40, 35, and 15\% over
epochs despite falling training loss. Removing real data in a related
simulation-only run reportedly restores baseline-level performance. Pouring
mixed-data runs reach 15--35\% and have normalization defects; a
simulation-only replacement reaches 85\% over 20 episodes, compared with
a 93\% baseline over 100. These sample sizes do not establish equivalence.
Drawer's real-plus-variant finetune decreases from 100\% to 5\%; it changes
both data sources and therefore does not isolate a synthetic-data effect.
Click-bell's 660-episode mixture reaches 100\% in screening on scales
1.41/2.00 but 0\% on the smallest scale and lacks 100-episode confirmation;
the recorded submission remains the 600-episode simulation-only bellstop run.
For mixer, reported mixing failures and final-data claims must be reconciled.

\paragraph{Other synthetic-variant experiments.}
Basket's 4,432-episode variant finetune reaches 43\%, versus an 84\%
baseline; conservative-rate rotation/size runs reportedly do not improve
that baseline. Hand-over's two finetuning lines, using different learning
rates over 3--5 epochs, reach 60--65\% versus 66\%. These observations
suggest task-dependent outcomes; without matched repeated evaluations they
do not establish statistical equivalence or a general failure of finetuning.

\section{Discussion and Limitations}
\subsection{Implementation lessons and observed failures}
\paragraph{Normalization and representation.}
Pouring evaluation with normalization statistics from another checkpoint
is recorded as 0/20. A mixed-data run shows excursions of
$\pm1.8$--$2.8\sigma$ on at least five state dimensions, attributed in the
source to quaternion-hemisphere ambiguity and a mean-sign flip on dimension
four. Statistics are now described as pinned to checkpoints. The record does
not establish a corrected, matched real-data rerun; the negative mixing
results therefore cannot establish that real demonstrations are inherently
unhelpful.

\paragraph{Task failures.}
The original analysis attributes approximately 63--69\% of table failures to
grasp errors of at least 10\,cm, with the object never moving; the underlying
failure count and checkpoint need to be identified. Assembly sometimes
releases the gripper near step 288, before alignment is complete. Pipette
failures concentrate near the handover grasp around step 286 of a
286-step demonstration, with limited subsequent correction. Drawer
body scales 0.56/1.12/1.6 yield 0--20\% in the recorded tests; basket
pitch at $20^\circ$, compared with $10^\circ$ training, degrades the tested
models. These observations describe weaknesses but do not rule out data or
implementation contributions. Failure-restart and heading-distribution
analyses for hand-over are mentioned in the source without sufficient
quantitative detail to establish a unique cause.

\subsection{Evidence boundaries}
Most measurements use one evaluation seed, and screening and confirmation
sample sizes differ. The pre-gate assembly checkpoint scores 73\% at seed
zero and 63\% at seed one; click-bell scores 91\% and 96\%, respectively.
These limited observations do not quantify seed variation for every task.
Checkpoint-selection effects, unmatched baseline settings, and unresolved
submission identities further limit causal interpretation. Generalization
outside tested randomization is limited: click-bell below scale 1.0 is
recorded at 0\%, with no training examples there; extreme drawer scales and
basket pitch above $20^\circ$ remain problematic. No hardware evaluation
has been performed. Real episodes are used only in training experiments,
and official results for most tasks remain pending in the available record.

\section{Conclusion}
We present a multi-policy competition entry with a common preparation and
evaluation workflow and task-specific adaptations. The recorded experiments
support promising local outcomes from synthetic-data retraining for mixer,
staged finetuning for table rearrangement, and history features for assembly.
Their effects should be interpreted under the respective experimental
conditions. Final checkpoint accounting, matched repeated evaluations,
implementation verification, and real-robot testing are the remaining steps
needed to strengthen the report's conclusions.

\bibliographystyle{plainnat}
\bibliography{references}

@misc{robosynchallenge,
  author = {Zhao, Runyi and Wu, Ruixin and Li, Chengkun and Zhang, Hongrui
    and Li, Ang and Jin, Ruixing and Deng, Yueci and Guo, Yingying
    and Ding, Lihe and Dong, Shaocong and Xue, Tianfan and Gao, Yanjun
    and Luo, Yudong and Poupart, Pascal and Wu, Simo and Jia, Kui
    and Zheng, Wei-shi and Liu, Guiliang},
  title = {{RoboSynChallenge}: Mastering Real-World Dexterity via
    Generalizing Synthesized Manipulation Skills},
  year = {2026},
  note = {arXiv:2608.12416 [cs.RO]},
  url = {https://arxiv.org/abs/2608.12416}
}

@misc{zhao2023act,
 author={Zhao, Tony Z. and Kumar, Vikash and Levine, Sergey and Finn, Chelsea},
 title={Learning Fine-Grained Bimanual Manipulation with Low-Cost Hardware},
 year={2023}, note={arXiv:2304.13705}, url={https://arxiv.org/abs/2304.13705}
}

@misc{oquab2023dinov2,
 author={Oquab, Maxime and Darcet, Timoth{\'e}e and Moutakanni, Th{\'e}o and others},
 title={{DINOv2}: Learning Robust Visual Features without Supervision},
 year={2023}, note={arXiv:2304.07193}, url={https://arxiv.org/abs/2304.07193}
}

@misc{shukor2025smolvla,
 author={Shukor, Mustafa and Aubakirova, Dana and Capuano, Francesco and others},
 title={{SmolVLA}: A Vision-Language-Action Model for Affordable and Efficient Robotics},
 year={2025}, note={arXiv:2506.01844}, url={https://arxiv.org/abs/2506.01844}
}
\end{document}